\documentclass{article}
\usepackage{spconf}
\usepackage{amsmath,amssymb,bm}
\usepackage{graphicx}
\usepackage{booktabs,tabularx,array}
\usepackage{microtype}
\usepackage[hidelinks,breaklinks]{hyperref}
\usepackage{xurl}
\usepackage{float}

\newcommand{\lossname}{bidirectional cross-modal contrastive loss}

\newcommand{\normop}{\mathcal{N}}
\newcommand{\protocol}[1]{\texttt{#1}}
\makeatletter
\renewcommand{\name}[1]{\gdef\@name{#1}}
\renewcommand{\@maketitle}{%
  \newpage\null\vskip -10pt
  \begingroup\centering
  {\large\bfseries\@title\par}\vskip 6pt
  {\normalsize\itshape\@name\par}\vskip 4pt
  {\normalsize\@address\par}
  \endgroup\vskip 5pt
}
\renewcommand{\section}{\@startsection{section}{1}{\z@}%
  {-1.6ex plus -.2ex minus -.2ex}{.7ex plus .1ex}%
  {\normalfont\normalsize\bfseries}}
\renewcommand{\subsection}{\@startsection{subsection}{2}{\z@}%
  {-1.3ex plus -.2ex minus -.2ex}{.6ex plus .1ex}%
  {\normalfont\normalsize\bfseries}}
\makeatother

\title{HAPE: Hybrid Alignment of Pretrained Encoders \\for Face--Voice Association Across Languages and Gender}
\name{Shuokun Cheng, Shuang Yang, Yuheng Fan, Shiguang Shan\thanks{This work is partially supported by the National Natural Science Foundation of China (No. 62276247 and U24A20332).}}
\address{State Key Laboratory of AI Safety,\\
Institute of Computing Technology, CAS, Beijing 100190, China\\
University of Chinese Academy of Sciences, Beijing 100049, China\\
\small\texttt{shuokuncheng@gmail.com}, \texttt{shuang.yang@ict.ac.cn},\\
\small\texttt{fanyuheng25@mails.ucas.ac.cn}, \texttt{sgshan@ict.ac.cn}}

\begin{document}
\maketitle
\setlength{\abovedisplayskip}{2pt}
\setlength{\belowdisplayskip}{2pt}
\setlength{\abovedisplayshortskip}{1pt}
\setlength{\belowdisplayshortskip}{1pt}

\begin{abstract}
The Face--voice Association across LAnguages and Gender (FLAG) 2027 challenge requires face--voice association models to generalize to languages unheard during training without relying on gender cues. For this target, we build shared face--voice embedding spaces on pretrained face and speech encoders, using two types of branches: one learns embedding heads with a \lossname{}, while the other fits canonical correlation analysis (CCA) projections to identity prototypes in closed form, without backpropagation. Under the gender-constrained protocol, iterative nullspace projection (INLP) is applied to remove gender directions from the embeddings, and branch distances are averaged with equal weights. Our system ranks third with an average equal error rate (EER) of 16.25\%. Code: \url{https://github.com/CUGfreshman/FLAG-2027-VIPL_LR-TEAM-SYSTEM}.
\end{abstract}

\section{Introduction}
\label{sec:introduction}

Face--voice association determines whether a face image and a speech segment belong to the same speaker~\cite{nawaz2019deep,saeed2023single}. Recent methods explore class separation and feature fusion~\cite{moscati2026inductive,hannan2025paeff}, and earlier challenges extend the task to multilingual settings~\cite{saeed2024synopsis,moscati2026linking}. Building on them, the Face--voice Association across LAnguages and Gender (FLAG) 2027 challenge~\cite{moscati2026face} examines two practical factors: speakers use languages unheard during training, requiring models to generalize across languages; and negative examples share the speaker's gender, preventing models from using gender differences to distinguish identities.

Pretrained encoders provide reusable representations, on which task-specific cross-modal mappings can be learned from identity-paired data with the features fixed. Such mappings can be learned by training lightweight projection networks on frozen encoder features~\cite{saeed2022fusion}, or obtained in closed form, as demonstrated by CSA~\cite{li2025csa}, which uses CCA to align unimodal features in general cross-modal tasks.

We adopt both approaches on frozen encoders: embedding heads trained on concatenated features from audio-visually aligned and modality-specific encoders, and CCA projections obtained in closed form from identity prototypes.

Our system finally achieves an average EER of 16.25\% in the evaluation phase and substantially outperforms the official FOP baseline, reducing the mean EER from 39.65\% to 19.53\% and from 36.40\% to 18.45\% under gender-constrained and unheard-language conditions, respectively.

\section{Method}
\label{sec:method}

\begin{figure*}[t]
  \centering
  \includegraphics[width=0.73\textwidth]{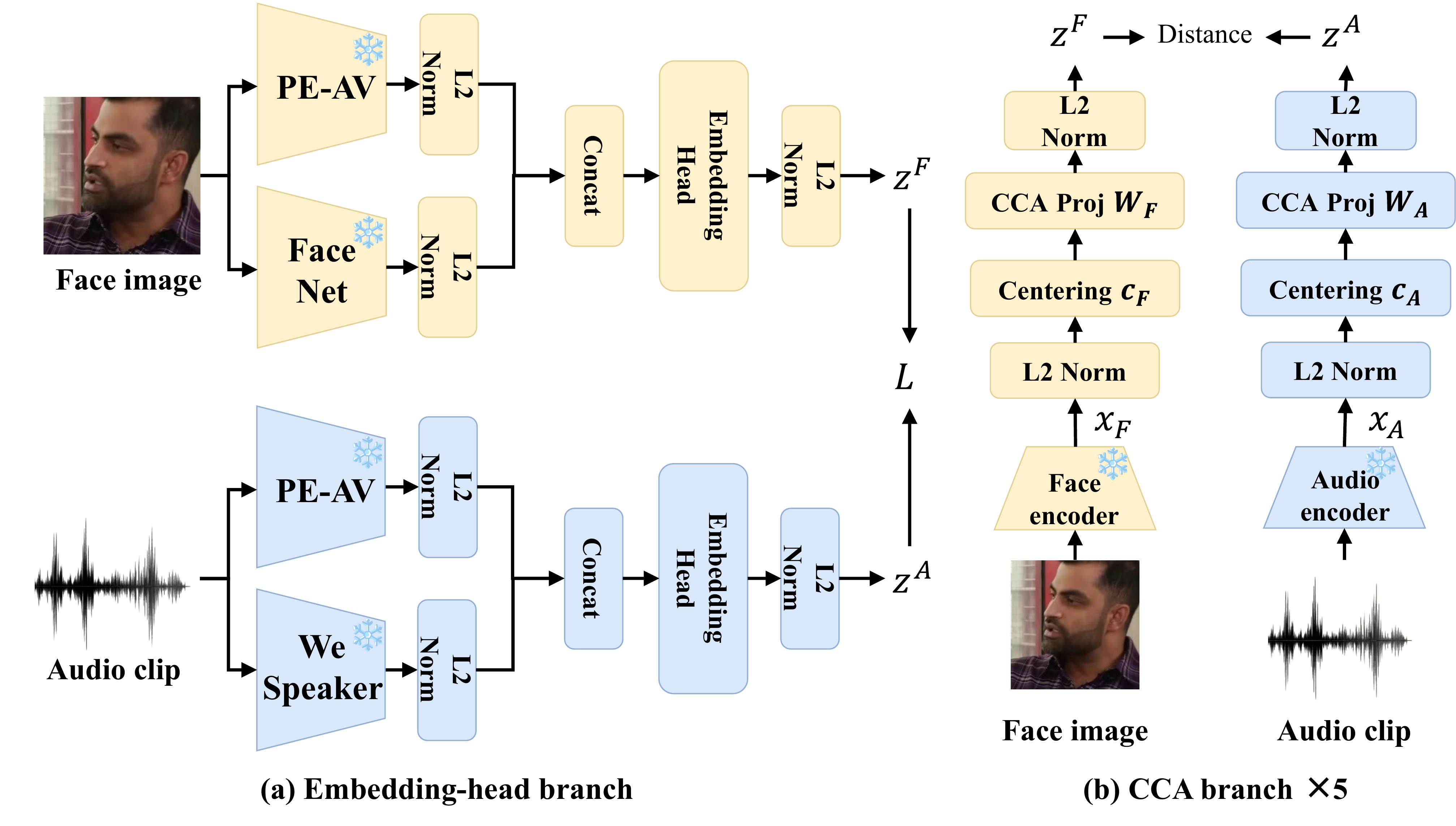}
  \vspace{-3pt}
  \caption{System architecture. All encoders are frozen. (a) The embedding-head branch; each head comprises layers of Linear, BatchNorm, ReLU, and Dropout with probability 0.5. (b) Illustration of the CCA branch; the five branches differ only in their encoders. Here, $x_m$ denotes the encoder features, $c_m$ the centering mean, and $W_m$ the CCA projection matrix, with $m\in\{F,A\}$.}
  \label{fig:system}
  \vspace{-3pt}
\end{figure*}

As shown in Fig.~\ref{fig:system}, HAPE has two types of branches on frozen pretrained encoders: the embedding-head branch, which trains two heads on concatenated encoder features of each modality, and five CCA branches, whose projections are obtained in closed form from identity prototypes. Every branch outputs a face embedding $z^F$ and an audio embedding $z^A$; under the \protocol{gender} protocol, INLP first removes gender directions, and the distances between them are then averaged over branches with equal weights.

\subsection{Embedding-Head Branch}
\label{sec:head}

The face features contain PE-AV~\cite{vyas2026pushing} and FaceNet~\cite{schroff2015facenet} features, and the audio features contain PE-AV and WeSpeaker~\cite{wang2023wespeaker} features (Fig.~\ref{fig:system}a). Following FOP~\cite{saeed2022fusion}, we train only the two embedding heads with separate parameters, producing 256-dimensional face and audio embeddings, $z^F$ and $z^A$, respectively. Training uses the positive face--voice pairs in the original data records. For both face and audio anchors, negatives are sampled from different identities within the same dataset. Let $d_{ij}=\lVert z_i^F-z_j^A\rVert_2$ denote the Euclidean distance between the face embedding of sample $i$ and the audio embedding of sample $j$. The \lossname{} is
\begin{equation}
\begin{aligned}
\mathcal{L}_{A\to F}
 &=2\sum_i w_i\,\mathbb{E}_{j\in Q_i^A}
    [d_{ii}-d_{ji}+\delta]_+,\\
\mathcal{L}_{F\to A}
 &=2\sum_i w_i\,\mathbb{E}_{j\in Q_i^F}
    [d_{ii}-d_{ij}+\delta]_+,\\
\mathcal{L}&=\mathcal{L}_{A\to F}+\mathcal{L}_{F\to A}.
\end{aligned}
\label{eq:loss}
\end{equation}
Here, $\mathcal{L}_{A\to F}$ uses audio anchors and $\mathcal{L}_{F\to A}$ uses face anchors; $\delta=0.2$; $Q_i^A$ and $Q_i^F$ are the corresponding negative sets, and $w_i$ is the normalized anchor weight.

\subsection{CCA Branches}
\label{sec:cca}

Table~\ref{tab:branches} lists five CCA branches. Each branch projects face and audio features into a 192-dimensional shared space.

For each training identity, we separately average the L2-normalized encoder features $x_m$ over its unique face images and audio clips to obtain face and audio identity prototypes. We obtain $W_m$ with the whitening-and-SVD procedure for linear CCA~\cite{andrew2013deep}, applied to ridge-regularized, weighted prototype covariances. Specifically, the prototype covariances are weighted by 10 for the 198 MAV-Celeb English training identities and by 1 for the 5,860 filtered VoxCeleb2 identities. We retain the leading 192 SVD directions and weight them by the square roots of their canonical correlations. During fitting, the covariances are computed using the weighted mean of all identity prototypes for centering. At inference, $c_m$ is the mean of the 198 MAV-Celeb English training identity prototypes and stays fixed.

\begin{table}[t]
  \centering
  \caption{Inputs to the five CCA branches. DINOv2$\times$3: final-layer CLS, patch mean, and block-12 CLS. Whisper-13: mean-pooled block-13 encoder output.}
  \label{tab:branches}
  \small
  \setlength{\tabcolsep}{2pt}
  \renewcommand{\arraystretch}{1.05}
  \begin{tabularx}{\columnwidth}{@{}l>{\raggedright\arraybackslash}X>{\raggedright\arraybackslash}p{0.24\columnwidth}@{}}
    \toprule
    Branch & Face input & Audio input \\
    \midrule
    CCA-1 & FaceNet & WeSpeaker \\
    CCA-2 & ImageBind~\cite{girdhar2023imagebind} & WeSpeaker \\
    CCA-3 & ArcFace~\cite{deng2019arcface} & WeSpeaker \\
    CCA-4 & concat(DINOv2~\cite{oquab2023dinov2}$\times$3, ImageBind) & WeSpeaker \\
    CCA-5 & ImageBind & Whisper-13~\cite{radford2023robust} \\
    \bottomrule
  \end{tabularx}
  \vspace{-3pt}
\end{table}

\subsection{Gender Projection and Scoring}
\label{sec:scoring}

Following INLP~\cite{ravfogel2020null}, under the \protocol{gender} protocol each branch performs three rounds on its embeddings $z^F$ and $z^A$, using unique media and ground-truth gender labels from the MAV-Celeb English training set. In round $t=0,1,2$, L2-regularized logistic regression estimates a shared face--voice gender direction $u_t$. This direction is first orthogonalized against the directions $u_0,\ldots,u_{t-1}$ obtained in the preceding $t$ rounds, then L2-normalized and removed from both embeddings:
\begin{equation}
z\leftarrow\normop\!\left(z-(z^\top u_t)u_t\right),
\label{eq:inlp}
\end{equation}
where $z$ is $z^F$ or $z^A$ and $\normop(\cdot)$ denotes L2 normalization. Under the \protocol{no\_gender} protocol, INLP is not applied, and $z^F$ and $z^A$ are used directly to compute distances. Finally, we average the face--voice Euclidean distances from $K=6$ branches with equal weights, using the same 6 branches and weights for English and Bangla:
\begin{equation}
d=\frac{1}{K}\sum_{k=1}^{K}\left\lVert z_k^F-z_k^A\right\rVert_2.
\label{eq:fusion}
\end{equation}

\section{Experiments}
\label{sec:experiments}

\subsection{Experimental Setup}
\label{sec:setup}

The embedding heads are trained for 300 epochs using Adam with a learning rate of $10^{-5}$ and weight decay of 0.01. The CCA ridge regularization coefficient is $10\,\mathrm{tr}(C_{mm})/D_m$, where $C_{mm}$ is the weighted covariance matrix of modality $m$ and $D_m$ is its feature dimension.

We use the official training subset released by the FLAG 2027 challenge and two external sources: the English subsets of MAV-Celeb V1 and V2~\cite{nawaz2021cross}, which together with the official subset form the MAV-Celeb English training set, and a subset of the VoxCeleb2 development set~\cite{chung2018voxceleb2}. For VoxCeleb2, we use a frozen SpeechBrain~\cite{ravanelli2021speechbrain} language identification model and discard segments whose top-1 prediction is Bangla or Assamese or that lack a valid prediction.

\subsection{Results}
\label{sec:results}

Table~\ref{tab:results} shows that our system outperforms the official FOP baseline~\cite{saeed2022fusion} under all four conditions and all three averages, reducing the overall EER from 35.32\% to 16.25\%.

\begin{table}[H]
\centering
\caption{EER (\%) under the four evaluation conditions.}
\label{tab:results}
\footnotesize
\setlength{\tabcolsep}{3pt}
\resizebox{\columnwidth}{!}{%
\begin{tabular}{@{}lccccccc@{}}
\toprule
& \multicolumn{2}{c}{no gender}
& \multicolumn{2}{c}{gender}
& \multicolumn{3}{c}{Averages} \\
\cmidrule(lr){2-3}
\cmidrule(lr){4-5}
\cmidrule(lr){6-8}
System & English & Bangla & English & Bangla
       & Gender & Bangla & Overall \\
\midrule
FOP (Baseline)~\cite{saeed2022fusion}
    & 29.10 & 32.90 & 39.40 & 39.90
    & 39.65 & 36.40 & 35.32 \\
\textbf{HAPE (ours)}
    & \textbf{12.24} & \textbf{13.72}
    & \textbf{15.87} & \textbf{23.18}
    & \textbf{19.53} & \textbf{18.45}
    & \textbf{16.25} \\
\bottomrule
\end{tabular}%
}
\vspace{-3pt}
\end{table}

\begingroup
\small
\bibliographystyle{IEEEbib}
\bibliography{references}
\endgroup
\end{document}